\documentclass[11pt]{article}
\usepackage[T1]{fontenc}
\usepackage{booktabs}
\usepackage{lmodern}
\usepackage[letterpaper,margin=1in]{geometry}
\usepackage{graphicx}
\usepackage{float}
\usepackage{amsmath,amssymb}
\usepackage{enumitem}
\usepackage[font=small,labelfont=bf]{caption}
\usepackage[colorlinks=true,linkcolor=blue,citecolor=blue,urlcolor=blue]{hyperref}
\hypersetup{pdftitle={Recovering Body-Specific Motion in Visual World Models of Cartoon Characters},pdfauthor={Amarnath R}}

\title{\fontsize{21}{25}\selectfont Recovering Body-Specific Motion in Visual\\World Models of Cartoon Characters}
\author{Amarnath R\\[2pt]
{\small Department of Information Technology, United Institute of Technology, Coimbatore, India}\\
{\small\texttt{amarnathresearch@gmail.com}}}
\date{}

\begin{document}
\maketitle
\thispagestyle{plain}

\begin{abstract}
Latent video world models predict future frames of animated characters. Two characters that look identical can still move differently, because their bodies have different dynamics profiles. For example, a stiff blob and its bouncy twin reach different heights under the same jump command. However, to our knowledge, the stage at which a world model loses such differences between twins has not been traced. A difference can be lost in the encoder, the predictor or the decoder, and silhouette IoU does not show which, because one shared prediction can overlap both twins. We investigated this by decoding true and predicted latents with the same decoder, which was trained only on true latents. We used ToonTwins, a benchmark of cartoon twins that differ only in their dynamics profiles, and animated animals from DeformingThings4D. On both datasets, decoded predicted latents recovered much less of the measured motion than decoded true latents. On ToonTwins, the twin differences were already smaller in the predicted latents before decoding. To reduce this loss, we added a profile-rank loss, which trains the model to rank each character from stiff to bouncy using a short summary of its body. It raised the recovered jump-height difference on ToonTwins from 27\% to 51\% of the true difference, without a reduction in silhouette IoU.
\end{abstract}


\section{Introduction}

\begin{figure}[H]
\centering
\includegraphics[width=\textwidth]{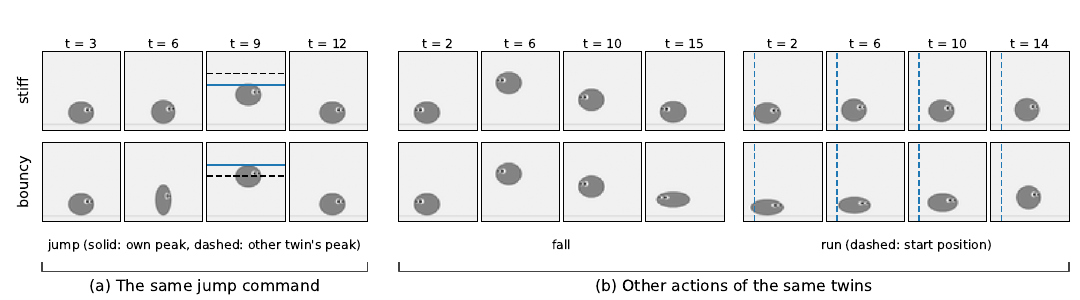}
\caption{Stiff and bouncy blob twins from ToonTwins \cite{amarnath_body}. (a) The same jump command lifts the bouncy twin higher. (b) The difference also shows in the fall and the run.}
\label{fig:twins}
\end{figure}

Video world models predict future frames from observed video and action inputs \cite{ha2018,hafner2023,bruce2024}. They learn a latent representation of a scene and use it to predict how the scene changes. A good prediction, however, does not guarantee that the model keeps the properties of the objects it observes. This matters for animated characters, which appear in the game and animation video that world models predict. In animation, a character shows its body dynamics, such as weight and stiffness, through the way it moves, which animators call squash and stretch \cite{thomas1981}. For example, a soft body flattens on landing, while a stiff body keeps its shape. This response belongs to the body and not to the action, so two characters that look identical, which we call twins, can still move differently. The same jump command, for instance, lifts the bouncy twin higher than the stiff one (\hyperref[fig:twins]{Fig.~\ref*{fig:twins}a}). So a world model should keep these body-specific differences when it predicts future motion. Recent world models are judged by frame quality, agent scores or playability \cite{hafner2023,bruce2024,valevski2024,alonso2024}, and recent probing work examines which hidden physical quantities can be read from their latent states \cite{tan2026}. However, the cited studies do not examine where a difference between look-alike bodies is lost along the encoder, the predictor and the decoder. They also do not test whether the difference survives in the decoded frames. In the latent world model we train on ToonTwins, the decoded predictions recover only 27\% of the true jump-height difference between twins.

To identify where this loss occurs, we divide a latent video world model into three stages. The encoder maps frames to latent states, the predictor produces future latent states, and the decoder renders them as frames. The loss could arise in any of them, because the encoder may drop the information, the predictor may pull the latent states of two bodies together, or the decoder may fail to draw a difference that exists. Frame metrics cannot distinguish these cases. For example, silhouette intersection over union (IoU) stays high when one shared prediction overlaps the silhouettes of both twins. To separate these cases, we decode the true and the predicted latent states with the same decoder and compare the body-specific motion in each. If the true states give more, the loss arises in the predictor or in how the decoder handles predicted states. On ToonTwins we also compare the twin differences in the latent states before decoding, where the decoder plays no part.

Comparing true and predicted latent states needs characters whose body differences are labelled. For this we use ToonTwins, a synthetic dataset of exact twin characters with labelled dynamics \cite{amarnath_body}. We also test whether the same loss occurs on 32 animated animals from DeformingThings4D \cite{li2021dt4d}, which have no such labels. On ToonTwins, the predicted latent states keep less of the difference between twins than the true states, and the decoded predictions recover less of the jump-height difference. On the animals, a related motion measure shows the same loss outside synthetic cartoons. Because this loss is already present in the predicted latent states, we then add a profile-rank loss. It trains the model's summary of each character's body, called the body code, to order characters from stiff to bouncy. The rank head is used only during training. The rank is an ordering and does not estimate physical parameters such as stiffness. Finally, to see whether the ordering extends beyond the training profiles, we leave one intermediate profile out of training and test whether the model places it between its two neighbours.

Our contributions are as follows.
\begin{enumerate}[leftmargin=*,itemsep=2pt]
\item We compare the body-specific motion recovered from true and predicted latent states on ToonTwins, and a related motion measure on DeformingThings4D, and find that the predicted states recover less in both.
\item We introduce a profile-rank loss that trains the body code to order characters from stiff to bouncy and raises the recovered jump-height difference on ToonTwins from 27\% to 51\% of the true difference.
\item We test an intermediate profile left out of training. The rank head orders it correctly with 94\% accuracy, but the jump-height difference does not improve measurably.
\end{enumerate}

\section{Related Work}

Action-conditioned video prediction predicts future frames from past frames and a control input \cite{oh2015}. Later work learns a latent model of the environment and uses it to train agents or to run an interactive game \cite{ha2018,hafner2023,bruce2024,valevski2024,alonso2024}. These world-model studies report frame quality, agent scores or playability. Joint-embedding predictive architectures, such as I-JEPA, predict target representations in an embedding space and not target pixels \cite{assran2023}, and LeJEPA gives a general training objective for this kind of learning \cite{lejepa2025}. However, the cited studies do not test whether the differences between bodies survive the prediction step. Training a predictor with mean squared error can give blurry predictions when several futures are plausible \cite{mathieu2016}. For two look-alike twins, a blurred prediction could be one response shared by both. We measure the loss in the predicted latents and do not test whether averaging causes it.

Other studies learn or infer physical properties from video. Galileo estimates the mass and friction of objects by fitting a physics engine to observed motion \cite{wu2015}. Interaction networks learn how objects and their relations change over time \cite{battaglia2016}. CLEVRER asks models to reason about collisions and their causes \cite{yi2020}. Tan et al. \cite{tan2026} study visually identical objects with hidden mass, drag and contact stiffness in a pushing environment. They test which of these quantities can be read from the latent states of action-conditioned world models, and whether the forecasts depend on them. In contrast, we trace where a difference between look-alike bodies is lost between the encoder, the predictor and the decoder, and we measure it in decoded frames of animated characters.

Rank-N-Contrast shows that a representation can be trained to follow the order of a continuous target \cite{zha2023}. We use a simpler form, a linear head trained with mean squared error on a scalar rank. We show that an ordinal training signal on the existing body code improves the recovery of body-specific motion from predicted latents. The body code is learned with a contrastive loss \cite{oord2018} and enters the predictor through feature-wise linear modulation \cite{perez2018}.

The studies above do not show whether a model that predicts future frames keeps the difference between two look-alike bodies. This is important when a model generates game or animation video, because a model that loses the difference gives bodies with different dynamics a more similar response. So we measure it directly, first by tracing the stage at which it occurs and then by testing whether a training signal on the body code reduces it. Earlier studies used the same characters. They showed that a body can be inferred from a few clips of other actions \cite{amarnath_body} and that actions transfer across body plans \cite{amarnath_transfer}, but neither tested the prediction of future frames.

\section{Datasets}

\subsection{ToonTwins}

Testing whether a model keeps body-specific motion needs characters that look identical and move differently by a known amount. Video of real characters does not give this control, because the experimenter does not set how each character moves, and the true difference between two bodies cannot be measured against a known value. So we use ToonTwins, a set of 2D cartoon characters built so that appearance does not reveal how a character moves \cite{amarnath_body}. Each character is defined by four factors, a body plan, a shape, a dynamics profile and a colour scheme. Their combinations give 144 characters (Table~\ref{tab:toontwins}). The dynamics profile multiplies the motion constants of the body plan, including jump strength, bounce, squash, bob, stride, crouch depth and fall gravity. For example, the jump strength is multiplied by 0.78 for stiff and by 1.22 for bouncy.

\begin{table}[H]
\centering
\caption{ToonTwins factors. Each clip is a fixed function of character, action and intent.}
\label{tab:toontwins}
\small
\begin{tabular}{@{}lll@{}}
\toprule
Factor & Values & Count \\
\midrule
Body plan & quadruped, biped, blob, limbless, multilimb, disjointed & 6 \\
Shape & shape 1, shape 2, shape 3 & 3 \\
Dynamics profile & stiff, firm, soft, bouncy & 4 \\
Colour scheme & two schemes & 2 \\
Characters & $6 \times 3 \times 4 \times 2$ & 144 \\
Twin groups & same body plan, shape and colour scheme & 36 \\
Action & run, jump, fall, turn, crouch & 5 \\
Intent & effort, direction, start position, frames before the action & 12 \\
Clips & $144 \times 5 \times 12$ & 8,640 \\
Clip format & 16 frames, 64 $\times$ 64 grey pixels (model input 48 $\times$ 48) & \\
\bottomrule
\end{tabular}
\end{table}

\begin{figure}[H]
\centering
\includegraphics[width=\textwidth]{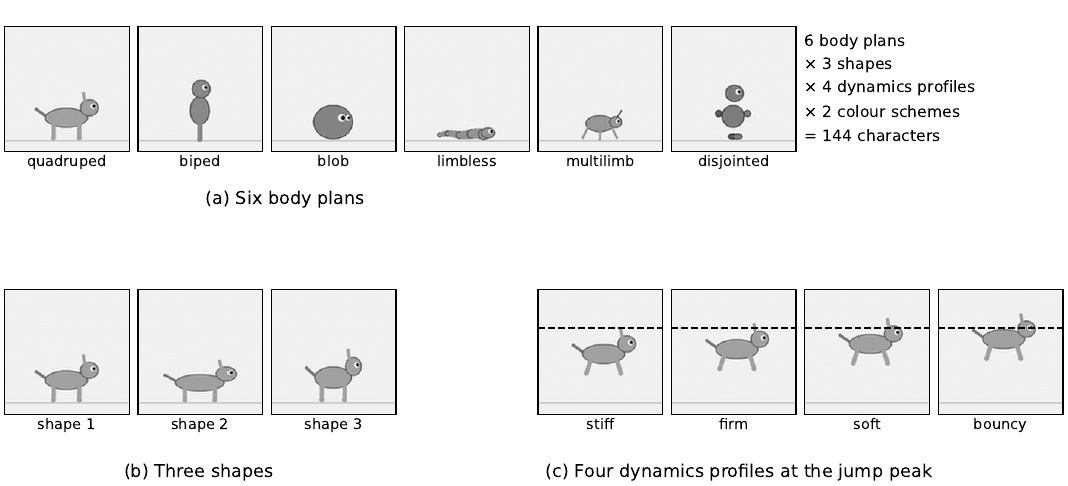}
\caption{ToonTwins characters. (a) Six body plans. (b) Three shapes of one body plan. (c) Four dynamics profiles of one character at the jump peak. The dashed line marks the stiff peak.}
\label{fig:dataset}
\end{figure}

Four characters with the same body plan, shape and colour scheme but different dynamics profiles form a twin group. There are 36 twin groups. Only their motion tells twins apart, because they look identical when standing. Each clip shows one of 5 actions (run, jump, fall, turn and crouch) under one of 12 intents. An intent sets the effort, the direction, the start position and the number of frames before the action, and it is shared by all characters. Every clip is a fixed function of the character, action and intent, so the true motion of any twin is known exactly. Figure~\ref{fig:dataset} shows the body plans, the shapes and the four dynamics profiles.

We split by unit, where a unit is one body plan with one shape, which gives 18 units. We use three folds, and each fold holds out one of the three shapes. A model trains on the 12 units of the other two shapes, so every body plan appears in training with other shapes, and it is tested on the 6 units of the shape left out. All four twins and both colour schemes of a unit stay on the same side of the split.

\subsection{DeformingThings4D}

\begin{figure}[H]
\centering
\includegraphics[width=\textwidth]{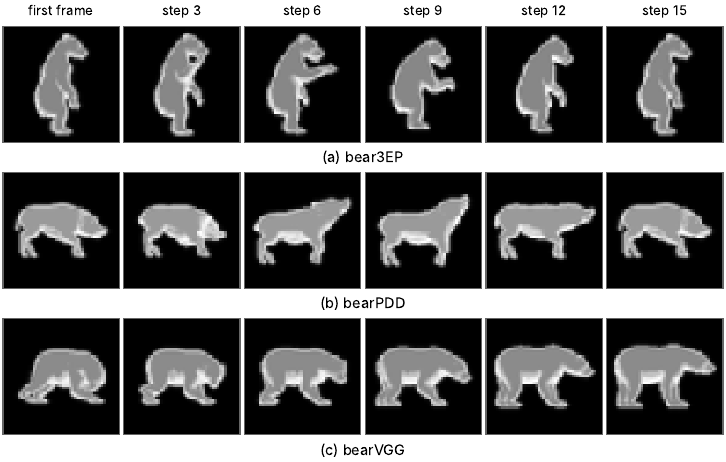}
\caption{DeformingThings4D clips of three bears performing the attack action, as a flat 2D side view.}
\label{fig:dt4ddata}
\end{figure}

We use DeformingThings4D to test whether the loss also occurs on motion that our generator did not produce. It contains animated 3D animals \cite{li2021dt4d}. We use 32 animals and 169 labelled animations in six action classes (walk, run, jump, fall, attack and idle). Each animation is rendered as a flat 2D side view, with the camera following the body so that the clips show changes in pose rather than translation. The animations are between 15 and 168 frames long. We extract three clips from each animation, which are the full animation, its first 75\% and its final 75\%, and each clip has 16 frames at 64 $\times$ 64 pixels. We convert each frame to grey, subtract the background brightness (the median of the border pixels), take the absolute value and scale the maximum to 1, so that the body is bright on a dark background. The model sees the frames reduced to 48 $\times$ 48 pixels by area averaging. We do not redistribute the data, which must be obtained from its original source. Figure~\ref{fig:dt4ddata} shows an example. The animals have action-class labels but no labels for their dynamics profiles, so there are no matched twins and no known ordering of their dynamics.

Some animals share the same animation but differ in appearance. We merge them into 21 motion groups, so that an animation seen in training never appears in testing. The animals belong to five families (bear, deer, canine, rabbit, and a mixed family containing cats, raccoons and hogs), and each fold leaves out the groups of one family. One group of four animals (canieLTT, huskydog3T, foxWDFS and pumaRW) spans two families. We test it in the canine fold and keep it in training in the other folds. The original list of groups was lost, so we reconstructed the grouping from the available animation data. This is a retrospective audit and not the original procedure. We merged animations that shared the same or closely matching vertex motion. The vertex motion of canieLTT and huskydog3T was identical, and the other merges, including the assignment of foxWDFS and pumaRW to this group, rest on the same inspection of closely matching vertex motion.

\section{Methodology}

\subsection{World Model}

\begin{figure}[H]
\centering
\includegraphics[width=\textwidth]{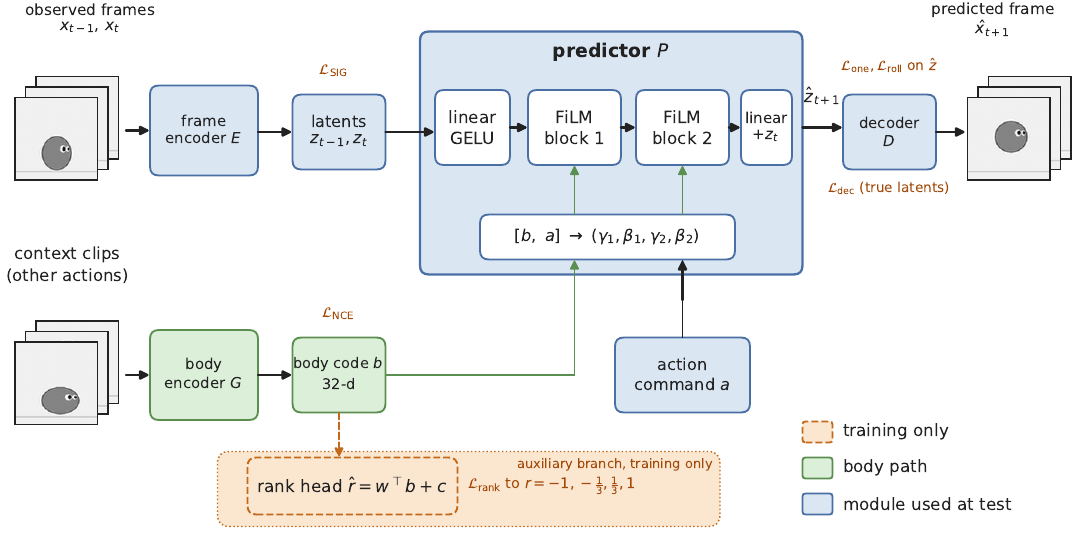}
\caption{The world model and its losses. The body code and the action command act on the predictor through FiLM. The dashed box is used only in training.}
\label{fig:arch}
\end{figure}

The world model has four parts, shown in Figure~\ref{fig:arch}. The frame encoder $E$ has three strided convolutions and a linear layer. It maps a frame $x_t$ to a latent $z_t \in \mathbb{R}^{128}$. The body encoder $G$ processes $K$ context clips $c_1,\dots,c_K$ of one character, taken from actions other than the one to be predicted. It encodes each clip with a small convolutional and temporal network applied to the frames and their differences, and averages over the clips,
\begin{equation}
z_t = E(x_t), \qquad b = \frac{1}{K}\sum_{k=1}^{K} G(c_k),
\label{eq:enc}
\end{equation}
which gives a body code $b \in \mathbb{R}^{32}$. The predictor $P$ takes the current latent and its change from the previous latent, and returns the next latent as the current latent plus a predicted change,
\begin{equation}
\hat{z}_{t+1} = P(z_t, z_{t-1}; b, a) = z_t + W_{\text{out}}\, h_2,
\label{eq:pred}
\end{equation}
where $a$ is the action command and $h_0 = \phi\big(W_{\text{in}}[z_t,\, z_t - z_{t-1}]\big)$, with $\phi$ the GELU function. Two residual blocks of width 512 follow, each modulated by feature-wise linear modulation \cite{perez2018},
\begin{equation}
h_l = h_{l-1} + \phi\big(W_l\, h_{l-1} \odot (1+\gamma_l) + \beta_l\big), \qquad l = 1, 2,
\label{eq:film}
\end{equation}
where $\odot$ is the element-wise product and a linear layer on $[b, a]$ gives $(\gamma_1, \beta_1, \gamma_2, \beta_2)$. The body code and the action command reach the predictor only through these scales and shifts, and they are not concatenated with the latent input. On ToonTwins the action command combines the action label, the effort of the intent and the number of frames before the action. On DeformingThings4D it consists of the action class only. The decoder maps a latent back to a $48 \times 48$ frame, $\hat{x} = D(z)$, with a linear layer and three transposed convolutions.

\subsection{Training}

All parts are trained together on windows of $L = 12$ frames, indexed $t = 0,\dots,L-1$. Let $\mathrm{MSE}$ be the mean squared error over the elements of a latent. The one-step loss trains the predictor to return the next latent from the true previous latents, starting at $t = 1$ because $z_{-1}$ does not exist,
\begin{equation}
\mathcal{L}_{\text{one}} = \frac{1}{L-2}\sum_{t=1}^{L-2} \mathrm{MSE}\big(P(z_t, z_{t-1}; b, a),\; z_{t+1}\big).
\label{eq:one}
\end{equation}
The one-step loss gives the predictor the true latents $z_t$ and $z_{t-1}$ at every step. The rollout loss feeds it its own earlier predictions instead. Starting from the first latent $z_0$, the predictor produces all $L-1$ later latents of the clip, and no true latent after $z_0$ is used. We set $\hat{z}_{0} = \hat{z}_{-1} = z_0$, which gives a zero initial velocity, and then roll out $\hat{z}_{k+1} = P(\hat{z}_k, \hat{z}_{k-1}; b, a)$. The loss is the mean squared error between the rolled-out and the true latents,
\begin{equation}
\mathcal{L}_{\text{roll}} = \frac{1}{L-1}\sum_{k=1}^{L-1} \mathrm{MSE}\big(\hat{z}_k,\; z_k\big).
\label{eq:roll}
\end{equation}
After $z_0$, the body code $b$ and the action command $a$ are the only true information about what comes next. The latents are also regularised toward a Gaussian distribution \cite{lejepa2025}. The regulariser measures the squared magnitude of the complex difference between the empirical and the Gaussian characteristic function. For $N$ latents in a batch, $M = 64$ random unit directions $u_m$ and $R = 15$ frequencies $t_r$ between 0.2 and 3, it compares the characteristic function of each projection with that of a standard normal,
\begin{equation}
\mathcal{L}_{\text{SIG}} = \frac{N}{MR}\sum_{m=1}^{M}\sum_{r=1}^{R} w(t_r)\,\Big|\tfrac{1}{N}\sum_{i=1}^{N} e^{\,\mathrm{i}\, t_r u_m^{\top} z_i} - e^{-t_r^2/2}\Big|^2,
\label{eq:sig}
\end{equation}
with $w(t) = e^{-t^2/2}$. The decoder is trained to redraw frames from the true latents with their gradient detached ($\mathrm{sg}$), so it does not change the encoder or the predictor. Its pixel loss weights body pixels five times as much as background pixels,
\begin{equation}
\mathcal{L}_{\text{dec}} = \frac{1}{|\Omega|}\sum_{p\in\Omega} w_p\,\big(D(\mathrm{sg}(z))_p - x_p\big)^2, \qquad w_p = \begin{cases} 5 & \text{body pixel} \\ 1 & \text{otherwise.} \end{cases}
\label{eq:dec}
\end{equation}

The body code is trained with a contrastive loss that pulls together the codes from two separate sets of context clips of the same character, and pushes away the codes of other characters \cite{oord2018}. Let $b_i^{A}$ and $b_i^{B}$ be the codes of character $i$ from the two sets, $s_{ij} = \cos(b_i^{A}, b_j^{B})/\tau$ with $\tau = 0.1$, and let $\mathcal{N}_i$ contain character $i$ and all characters except its colour-pair character. Then
\begin{equation}
\mathcal{L}_{\text{NCE}} = -\frac{1}{2N}\sum_{i=1}^{N}\left[\log\frac{e^{s_{ii}}}{\sum_{j\in\mathcal{N}_i} e^{s_{ij}}} + \log\frac{e^{s_{ii}}}{\sum_{j\in\mathcal{N}_i} e^{s_{ji}}}\right].
\label{eq:nce}
\end{equation}
Colour pairs are never negatives for each other, because they have the same motion. The predictor receives the code $b^{A}$ from the first set of context clips. On ToonTwins each batch of 16 holds 4 complete twin groups, so the negatives include twins, which can be told apart only by how they move. The total loss is
\begin{equation}
\mathcal{L} = \mathcal{L}_{\text{one}} + 0.5\,\mathcal{L}_{\text{roll}} + 0.1\,\mathcal{L}_{\text{SIG}} + \mathcal{L}_{\text{dec}} + 0.5\,\mathcal{L}_{\text{NCE}} + \mathcal{L}_{\text{rank}},
\label{eq:total}
\end{equation}
where $\mathcal{L}_{\text{rank}}$ is zero for F0 and F3 and is defined in Section~\ref{sec:rank}, with a weight of 1.0. We train with AdamW (learning rate 0.001, weight decay 0.0001) on a one-cycle schedule for 3,000 steps. Gradients are clipped at 1.0.

\subsection{Where the Motion Is Lost}
\label{sec:lost}

\begin{figure}[H]
\centering
\includegraphics[width=0.9\textwidth]{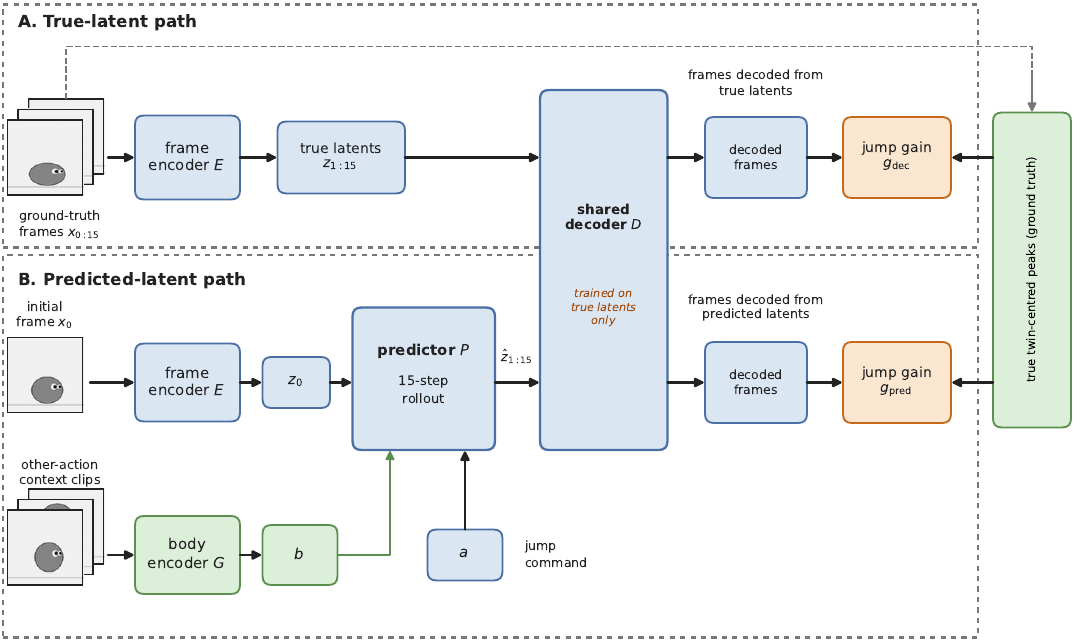}
\caption{Diagnosis on ToonTwins. One decoder, trained on true latents only, reads the true latents and the latents rolled out by the predictor.}
\label{fig:diag}
\end{figure}

We compare two kinds of latent states, as Figure~\ref{fig:diag} shows. True latents come from encoding the real frames. Predicted latents come from rolling the predictor forward for 15 steps from the first frame, with the body code and the action command. We decode both with the same decoder and measure how much body-specific motion each one shows. The body code is computed from context clips of the same character that exclude the action being predicted.

On ToonTwins we measure the jump. Let $\bar{y}_t$ be the intensity-weighted centre row of the body in frame $t$. The height is $h_t = \bar{y}_0 - \bar{y}_t$, and the peak of a rollout is $P = \max_{t\le 15} h_t$. For each set $\mathcal{T}$ of four twins with the same action and intent, we subtract the mean peak of the set, $\tilde{P}_i = P_i - \frac{1}{4}\sum_{j\in\mathcal{T}} P_j$. This removes the component shared by the twins and retains their body-specific difference. With $\tilde{P}^{\text{true}}_i$ from the true clips and $\tilde{P}^{\text{dec}}_i$ from decoded frames, the jump gain is the slope through the origin,
\begin{equation}
g = \frac{\sum_i \tilde{P}^{\text{dec}}_i\, \tilde{P}^{\text{true}}_i}{\sum_i \big(\tilde{P}^{\text{true}}_i\big)^2}.
\label{eq:gain}
\end{equation}
A gain of 1 means the full difference between twins is shown, and 0 means none. Because the gain is a slope, values below 0 or above 1 are also possible. We report the decoder gain $g_{\text{dec}}$, which uses decoded true latents, and the prediction gain $g_{\text{pred}}$, which uses decoded predicted latents. We also read the true latents with a linear probe to get an encoder gain. The probe is a ridge regression from the twin-centred true latent at one step to the twin-centred height at that step, with the penalty chosen by leave-one-out cross-validation inside the training characters only. It is fitted on the training characters of a fold and scored on the held-out shapes. It is run separately for each step and each model, so the held-out shapes play no part in choosing the penalty. We also compare the size of the twin differences in the latents. For this we centre the true latents $z$ and the predicted latents $\hat z$ within each set of four twins, which gives $\tilde z$ and $\tilde{\hat z}$. For each test clip and step the ratio is $\|\tilde{\hat z}\|_2 / \|\tilde z\|_2$, where the norm is taken over the 128 values of the latent of one twin. For each model we take the median over test clips at each of the steps 8 to 10, which cover the jump peak, and then average over these steps and over the trained models. The latents are not normalised.

There are no twins on DeformingThings4D, so we measure how the silhouette of an animal changes during an action. For each frame we compute five soft silhouette moments $m(t)$. They are the area, the centre in x and in y, and the spread in x and in y. For decoded frames the change is measured relative to the decoded first frame. We centre the change by subtracting its mean over the test clips of the same action, as in the twin centring used on ToonTwins. We then divide each moment by the standard deviation of its true centred change, calculated over the test clips and the 15 steps of the fold. The same scale is applied to the true and the decoded changes, so that the five moments count equally. Actions that occur in only one motion group of the fold are left out. This scale defines the metric only and is not used in training or model selection. With this centred and scaled change $\tilde{\Delta}$, the gain has the same form as Equation~\ref{eq:gain},
\begin{equation}
g = \frac{\sum \tilde{\Delta}^{\text{dec}}\, \tilde{\Delta}^{\text{true}}}{\sum \big(\tilde{\Delta}^{\text{true}}\big)^2},
\label{eq:gaindt}
\end{equation}
where the sums run over clips, the 15 steps and the five moments, and $\tilde{\Delta}^{\text{dec}}$ comes from decoded true latents or from decoded predicted latents. The training windows have 12 frames, so the training rollout has 11 predicted steps, and the test rollout has 15 steps. On ToonTwins the jump peak falls at steps 8 to 10, inside the training horizon, and the twin-difference ratio is measured only there. On DeformingThings4D the gain uses all 15 steps, so error that grows over a longer horizon may add to the gap.

The decoder is trained on true latents only, so a low prediction gain may come from the predictor or from a decoder that does not draw predicted latents well. On ToonTwins the two cases can be separated, because the size of the twin differences in the latents shows the loss before any decoding. On DeformingThings4D only the decoder comparison is available. Its measure also differs from the ToonTwins measure, because it centres the change in silhouette moments across clips of the same action. It measures how much of the variation between clips of an action is recovered, and it is not a matched twin difference.

\subsection{Profile-Rank Loss}
\label{sec:rank}

The dynamics profiles of ToonTwins have a predefined order from stiff to bouncy, and the generator moves all their constants together along this order. We give stiff, firm, soft and bouncy the ranks $r = -1$, $-1/3$, $1/3$ and $1$. The ranks are ordinal labels and not physical parameters, because the constants are animation values such as jump strength and squash. The loss orders characters by how they move and does not estimate any of these constants. The profile-rank loss adds a linear head on the 32-value body code that predicts the rank of the character, and trains it with mean squared error at weight 1.0,
\begin{equation}
\mathcal{L}_{\text{rank}} = \big(w^{\top} b + c - r\big)^2,
\label{eq:rank}
\end{equation}
where $w$ and $c$ are the weights and bias of the head. In F1 the head is used only during training, and the predictor receives only the body code. The rank loss is back-propagated through the body code into the body encoder $G$, together with the contrastive loss. We chose the weight in a 300-step pilot on the first fold and seed, and did not tune it further. In the pilot a weight of 0.1 did not produce effective rank learning, and 1.0 did. Table~\ref{tab:models} lists the four models we compare. F2 and F3 test whether the rank improves prediction when it is supplied to the predictor directly. F2 replaces $b$ by $[b;\, \hat{r}]$, where $\hat{r} = w^{\top} b + c$ is the head output. F3 replaces $b$ by $[b;\, r]$, where $r$ is the true rank, and it has no rank loss.

\begin{table}[H]
\caption{Models compared. F1 is the profile-rank model of this paper.}
\label{tab:models}
\centering
\small
\begin{tabular}{@{}ll@{}}
\hline
\textbf{Model} & \textbf{Change from the baseline} \\
\hline
F0 & None. The model of the previous section. \\
F1 & Adds the profile-rank loss on the body code. \\
F2 & F1, and the rank predicted by the head is appended to the body code. \\
F3 & The true rank is appended to the body code at training and test, as an oracle-rank reference. \\
\hline
\end{tabular}
\end{table}

\begin{figure}[H]
\centering
\includegraphics[width=\textwidth]{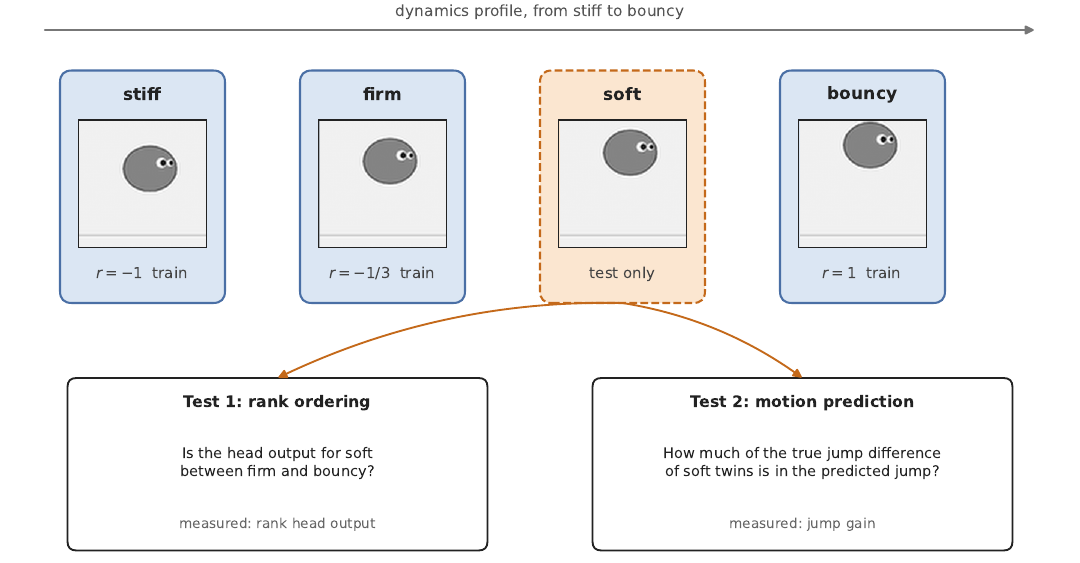}
\caption{Design of the unseen-profile test. The model is trained on stiff, firm and bouncy twins. Soft twins are used only for the two tests.}
\label{fig:design}
\end{figure}

To test whether the rank head can order an intermediate profile that was excluded from training (Figure~\ref{fig:design}), we repeat F0 and F1 with the soft profile removed. Only stiff ($-1$), firm ($-1/3$) and bouncy ($1$) are seen. At test, the soft twin is new. We check whether the rank head places it between firm and bouncy, and we measure the jump gain for it separately. As a reference, we also check where the F0 head, which never receives a rank loss, places soft. Under a uniformly random order of the three profiles, soft would fall between firm and bouncy one time in three, although an untrained head need not behave like a random order.

\subsection{Counterfactual Twin-Difference Losses}

As a comparison, we also trained models that learn the differences between twins directly. Let $c(\cdot)$ subtract the mean over the four twins of a group. It is applied separately to each action and intent in the batch. The latent loss compares the centred predicted rollout with the centred true latents, which are detached,
\begin{equation}
\mathcal{L}_{\text{lat}} = \mathrm{MSE}\big(c(\hat{z}_{1:L-1}),\; c(z_{1:L-1})\big).
\label{eq:lat}
\end{equation}
The pixel loss decodes the predicted latents with the decoder weights frozen for this term, and compares the centred frames with the centred true frames,
\begin{equation}
\mathcal{L}_{\text{pix}} = \mathrm{MSE}\big(c(D(\hat{z}_{1:L-1})),\; c(x_{1:L-1})\big).
\label{eq:pix}
\end{equation}
We added them to Equation~\ref{eq:total} with weights 5, 20 and 80 for the pixel loss and 2.5, 10 and 40 for the latent loss. The seventh run uses both losses together, with weight 20 for the pixel loss and 10 for the latent loss. We report all seven and select none. These runs put the four twins of a group in the same batch. The baseline for these runs, called A, uses the same sampler and neither extra loss. It reached a lower gain than the original baseline, so we also compare with the original baseline.

\subsection{Statistics}

A unit is a body plan with a shape on ToonTwins and a motion group on DeformingThings4D. We average the gains of all runs within a unit, so each unit counts once. Each unit is tested in one fold, and seeds change the initialisation and the batch order. Differences between models are paired by unit. We report the mean difference with a 95 percent confidence interval from a two-level bootstrap with 10,000 draws, first over body plans (or families) and then over units. We test with a Wilcoxon signed-rank test over units and correct the p values with the Holm method within each experiment. Units of one body plan are not independent, because the 18 ToonTwins units sit in 6 body plans. Because of this, we treat the two-level bootstrap interval as the main result and the unit-level Wilcoxon test as supporting evidence. We also check the sign of the difference in each body plan with an exact sign-flip test over the six body-plan means, whose smallest possible p value is 0.031, so it has little resolution. At test time the body code is the mean over two clips from each of the other four actions, which gives eight clips.

All models in a comparison use the same context clips and the same first frame for the rollout. We used folds 0 to 2 and seeds 0 to 2, except for the first diagnosis on ToonTwins, which used five seeds. The configuration files in the archive list the remaining hyperparameters. As a measure of frame quality, we report the silhouette IoU between predicted and true frames at a threshold of 0.25.

\section{Results}

\subsection{Diagnosis of the Lost Motion}

Figure~\ref{fig:diag} compares the two paths on ToonTwins. A linear probe on the true latents recovered the twin difference with a gain of 1.00, so the encoder kept it. The decoder, which saw only true latents in training, recovered a gain of 0.945 from them (CI 0.847 to 1.066). However, from the latents rolled out by the predictor it recovered 0.258 (CI $-0.03$ to 0.60). At the jump peak, the centred twin differences in the predicted latents were 0.34 times as large as those in the true latents, and the predicted-to-true ratio was below 1 in all 15 runs. This ratio is measured before any decoding, so the loss is already present in the predicted latents.

\begin{figure}[H]
\centering
\includegraphics[width=\textwidth]{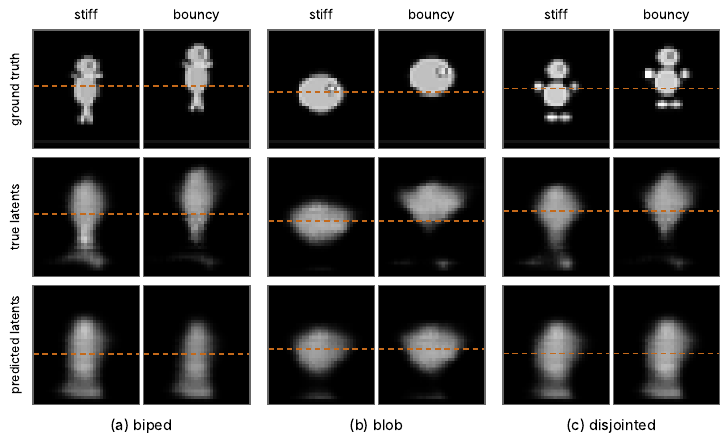}
\caption{Frames at the jump peak from one fresh model (fold 0, seed 0), as ground truth and as decoded from true and from predicted latents. The dashed line marks the stiff twin.}
\label{fig:frames}
\end{figure}

Figure~\ref{fig:frames} shows frames from one fresh model for three held-out units. At the jump peak the true latents decode to a bouncy twin that is higher than the stiff twin in all three. The predicted latents give a smaller difference for the blob and the disjointed body, and almost none for the biped. We made this run for illustration only. It used the same training code, hyperparameters, fold and seed as the original run, but different hardware, and we did not force deterministic kernels. Its twin-difference ratio at steps 8 to 10 was 0.36, close to 0.34, and the encoder probe remained accurate (R$^2$ 0.99). However, its jump gain from predicted latents was $-0.02$, against 0.22 in the original run with the same fold and seed and 0.17 to 0.60 across the five original seeds of fold 0. This run is illustrative and not representative, and we did not find the cause of the difference.

On DeformingThings4D the decoder recovered a gain of 0.748 (CI 0.686 to 0.816) from true latents and 0.193 (CI 0.101 to 0.292) from predicted latents. The difference of $-0.555$ (CI $-0.693$ to $-0.444$) was negative in all 21 motion groups (Holm $p < 0.001$), and centring each clip by the mean of the other clips of its action, leaving out the clip itself, gave the same value ($-0.557$). Giving the predictor the body code in addition to the action raised the predicted gain by only 0.04 (CI $-0.02$ to 0.09, Holm $p = 0.33$). Figure~\ref{fig:dt4dframes} shows decoded frames from one fresh model for the first three bear-fold groups listed in Appendix~\ref{app:groups}, at the middle and final frames of the attack clip. The decoded true latents keep the pose of each animal, while the decoded predicted latents give a smoother body with less pose change. For the four groups of this fold the fresh run gave 0.78 from true and 0.31 from predicted latents, against 0.79 and 0.33 for the mean of the three original seeds.

On DeformingThings4D we cannot separate the predictor from the decoder, because part of the gap may come from the decoder reading predicted latents less well than true ones. The retained fractions on the two datasets, about 27\% and 26\%, come from different measures, so they are a qualitative parallel and not one quantity measured twice. We call the DeformingThings4D result motion variation and keep the term twin-specific motion difference for ToonTwins.

\begin{figure}[H]
\centering
\includegraphics[width=\textwidth]{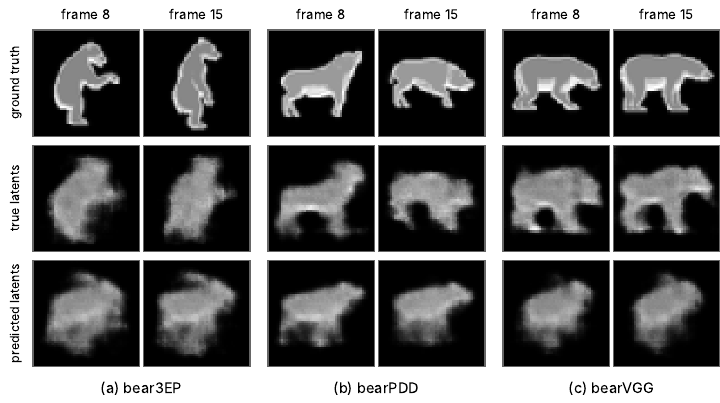}
\caption{Frames from one fresh model for three bear groups (attack), as ground truth and as decoded from true and from predicted latents.}
\label{fig:dt4dframes}
\end{figure}

\subsection{Effect of the Profile-Rank Loss}

\begin{figure}[H]
\centering
\includegraphics[width=\textwidth]{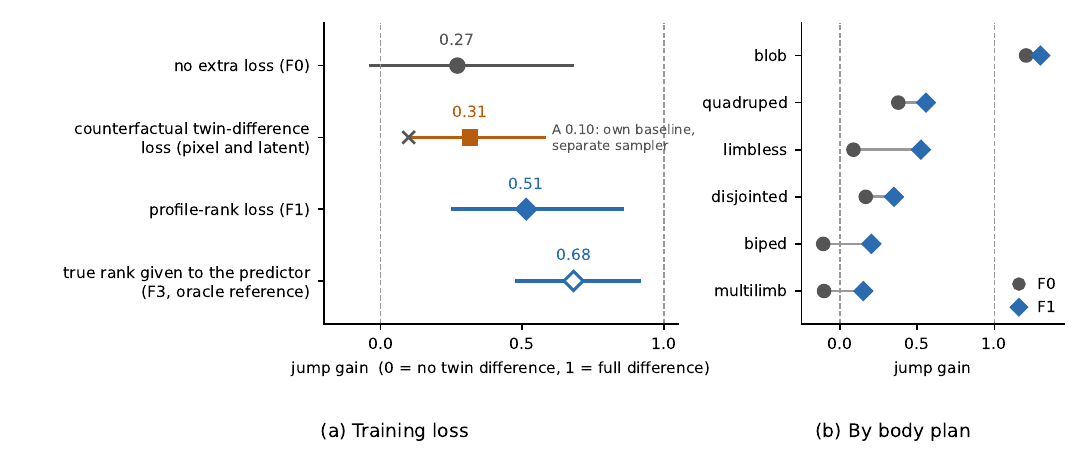}
\caption{Jump gain on ToonTwins. (a) Unit-level means with 95\% intervals; the grey cross is baseline A and the open diamond the oracle-rank reference. (b) Body-plan means for F0 and F1.}
\label{fig:effect}
\end{figure}

Figure~\ref{fig:effect}a compares the jump gain of predicted latents across the models in the figure. The original baseline reached 0.26 and the no-rank baseline F0 reached 0.27. The profile-rank loss (F1) raised the gain to 0.51, a difference of 0.243 from F0 (95\% CI 0.130 to 0.365), and F1 was higher in 17 of 18 units (Holm $p < 0.001$). Appending the predicted rank to the body code (F2) gave 0.43, which did not differ clearly from F1 (F1 minus F2 is 0.080, CI $-0.046$ to 0.260). Giving the predictor the true rank (F3) gave 0.68, so F1 improved the recovery but did not reach this oracle-rank reference. The silhouette IoU did not fall, with 0.446 for F0 and 0.462 for F1.

The counterfactual losses raised the gain over their own baseline A, which reached only 0.10 (grey cross in Figure~\ref{fig:effect}a). Table~\ref{tab:cf} lists all seven counterfactual runs, and the figure shows the strongest of them. This run, with the pixel and latent losses together, gained 0.22 over A (Holm $p = 0.003$), and none of the other six differed clearly from A. Against the original baseline the same run gained 0.06 (CI $-0.10$ to 0.19, $p = 0.28$), while F1 gained 0.26 (14 of 18 units, $p = 0.003$). Consequently, part of the gain over A comes from the lower baseline of A. These comparisons with the original baseline are paired by unit across experiments, and each experiment used its own seeds.

\begin{table}[H]
\centering
\caption{All seven counterfactual losses against baseline A. Difference in jump gain with 95\% CI, units higher out of 18, and Holm $p$.}
\label{tab:cf}
\small
\begin{tabular}{@{}llcccc@{}}
\toprule
Loss & Weight & Difference & 95\% CI & Units higher & Holm $p$ \\
\midrule
Pixel & 5 & 0.085 & $-0.041$ to 0.209 & 12 & 0.43 \\
Pixel & 20 & 0.075 & $-0.048$ to 0.208 & 12 & 0.43 \\
Pixel & 80 & 0.143 & $-0.009$ to 0.291 & 13 & 0.11 \\
Latent & 2.5 & 0.008 & $-0.118$ to 0.127 & 9 & 0.87 \\
Latent & 10 & 0.134 & $-0.017$ to 0.275 & 13 & 0.17 \\
Latent & 40 & 0.124 & $-0.039$ to 0.285 & 11 & 0.24 \\
Both & 20 and 10 & 0.216 & 0.080 to 0.337 & 14 & 0.003 \\
\bottomrule
\end{tabular}
\end{table}

Figure~\ref{fig:effect}b shows the effect by body plan. F1 was higher in all six body plans (exact sign test over the six means, $p = 0.031$). Gains differed widely between body plans. Only the blob reached gains above 1, with 1.21 for F0 and 1.30 for F1. The biped and the multilimb body plans had gains near or below zero for F0 and reached 0.20 and 0.15 with F1. With F1, five of the six body plans stayed below a gain of 1.

\subsection{An Unseen Dynamics Profile}

\begin{figure}[H]
\centering
\includegraphics[width=\textwidth]{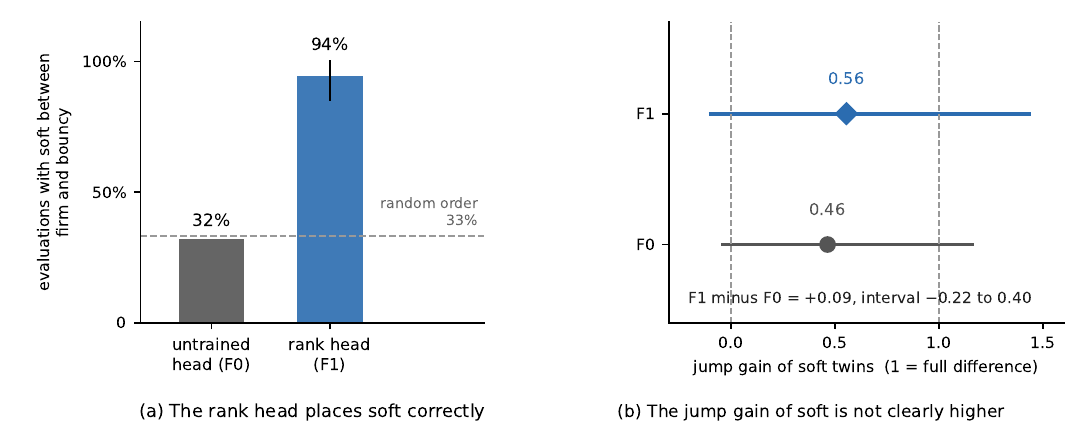}
\caption{Unseen soft profile. (a) Share of 108 evaluations in which the rank head places soft between firm and bouncy, against the random-order reference of 1/3. (b) Jump gain of soft twins for F0 and F1.}
\label{fig:unseen}
\end{figure}

In a separate experiment we removed the soft profile from training. F0 and F1 were trained on stiff, firm and bouncy twins. For F1 the corresponding ranks were $-1$, $-1/3$ and $1$. Both models were tested on soft twins that they had not seen during training. For soft twins the mean output of the rank head was 0.24 (CI 0.07 to 0.45), between firm ($-0.34$) and bouncy (0.76). The head placed soft between firm and bouncy in 94\% of 108 evaluations. An evaluation is one reading of the head for one character. Each of the 18 units contributed six evaluations, two characters with three seeds each. These six evaluations are not independent, so the 94\% is descriptive and does not count 108 independent trials. Per unit, the rank head placed soft correctly in 6 of 6 evaluations for 15 units, in 5 of 6 for one unit, in 4 of 6 for one unit and in 3 of 6 for one unit (Figure~\ref{fig:unseen}a). Under a uniformly random order of the three profiles, soft would fall between firm and bouncy with probability 1/3. An untrained head need not behave like a random order, so we also report the untrained F0 head, which placed soft between firm and bouncy in 32\% of evaluations. 

The decoded jump height of the soft twins fell between the firm and bouncy values less often than the rank did, in 67\% of evaluations for F1 and 51\% for F0 (difference 0.156, CI $-0.007$ to 0.316, Holm $p = 0.10$).

The jump gain over all four profiles still rose from 0.31 to 0.52 (difference 0.207, CI 0.110 to 0.306, 17 of 18 units, Holm $p < 0.001$), and F1 was higher in all six body plans. For the unseen soft twins alone, the gain rose from 0.46 to 0.56. However, the difference of 0.09 has a CI from $-0.22$ to 0.40 (11 of 18 units, Figure~\ref{fig:unseen}b). The rank head ordered the unseen profile reliably, but this did not give a measurable change in its jump height.

\section{Discussion}

On ToonTwins the twin difference is already smaller in the predicted latents before decoding, so the loss does not come from the decoder alone. The decoded gain and the latent ratio agree, which supports the view that much of the loss occurs during prediction and not only during decoding. The profile-rank loss supervises the body code during training, and the predictor receives this body code at every step. The rank head is not used at inference. It raised the decoded jump gain to about half of the true difference. It also raised the twin distance in the predicted latents at the jump peak from 0.34 to 0.58 of the true distance. Giving the predictor the true rank raised the gain further to 0.68, above the 0.51 of the predicted rank, so the predicted rank loses part of the information in the profile label.

The counterfactual twin-difference losses raised the gain over their own baseline A, but not clearly over the original baseline. The sampler they used also gave a lower baseline gain. The profile-rank loss differs from them in that it needs an ordinal label for each training character, and it does not need paired twins in a batch.

In the unseen-profile test the rank head ordered the new profile correctly, but the jump height for it did not improve measurably. Across the experiments, supervising the body code with an ordinal target improved the predicted twin difference. However, we measured the model outputs and not the predictor's internal computations, so the results do not show that the predictor uses a scalar stiffness coordinate. We did not test why the ordering did not carry over to the jump height.

\section{Limitations}

All claims about the profile-rank loss come from ToonTwins, where the dynamics profile is known. We did not test the profile-rank loss on DeformingThings4D, which has no such label. We trained one architecture with a small encoder and a deterministic predictor, so we do not know whether the same loss of motion occurs in larger, stochastic or differently built video world models. ToonTwins is synthetic, and these findings may not generalise to natural video.

Each fold holds out one shape, so we test transfer to new shapes within known body plans and not to new body plans. Each ToonTwins unit was tested in one fold, with three seeds for each model in the rank experiments. We did not tune the rank weight of 1.0, so another value may work better. The counterfactual weights were set from loss magnitudes in a pilot, and all strengths are reported. Comparisons with the original baseline are paired by unit across experiments that used a different number of seeds.

The jump gain measures one action and one kind of body difference. The rank loss needs a known order of profiles, so it cannot be applied without one. The DeformingThings4D grouping is a retrospective reconstruction, as described in the Datasets section, and the final group list is given in Appendix~\ref{app:groups}. The decoder was trained on true latents only, so on DeformingThings4D part of the gap may come from the decoder. The recovered fractions on ToonTwins (about 27\%) and DeformingThings4D (about 26\%) come from different measures and are not directly comparable.

\section{Conclusion}

In the tested latent video world model, predicted latents retained less body-specific motion than true latents. On ToonTwins, the decoded predicted latents recovered about a quarter of the twin difference that the decoded true latents recovered, and the twin difference was already smaller in the predicted latents before decoding. DeformingThings4D showed a similar reduction in the decoded prediction, although the predictor and decoder contributions could not be separated. On ToonTwins, a profile-rank loss on the body code raised the recovered jump-height difference from 27\% to 51\% of the true difference without a reduction in mean silhouette IoU. When the soft profile was excluded from training, the rank head placed it between its two neighbours in 94\% of evaluations, but the jump height for that profile did not improve measurably. Future work should (a) test a rank-style loss where profile labels exist for natural video, (b) separate the predictor from the decoder on DeformingThings4D, and (c) improve the predictor's use of body-code information for profiles not seen during training.

\section*{Data and Code Availability}

ToonTwins is described in \cite{amarnath_body}. The 8,640 ToonTwins clips and their generator are archived at \url{https://doi.org/10.5281/zenodo.24861355}. The training and analysis code, the configurations, the per-run results for all experiments and the final list of 21 motion groups are available at \url{https://github.com/amarnathresearch/recovering-body-specific-motion}. The DeformingThings4D data must be obtained from its original source. The repository does not contain the original grouping script or pairwise similarity records, so the retrospective grouping decisions cannot be reconstructed exactly.

\appendix
\refstepcounter{section}\label{app:groups}
\section*{Appendix \thesection. DeformingThings4D Motion Groups}

Table~\ref{tab:groups} lists the 21 reconstructed motion groups with their families. Each group is held out as a whole, in the fold of the family shown. The group of canieLTT, huskydog3T, foxWDFS and pumaRW spans two families, and we test it only in the canine fold, where all four animals are held out together. In the other folds it is in training.

\begin{table}[H]
\caption{The 21 reconstructed motion groups used as units on DeformingThings4D.}
\label{tab:groups}
\centering\small
\begin{tabular}{@{}lll@{}}
\toprule
Group & Animals in the group & Family and fold \\
\midrule
bear3EP & bear3EP, bear84Q, bear9AK & bear \\
bearPDD & bearPDD & bear \\
bearVGG & bearVGG & bear \\
grizzRSS & grizzRSS & bear \\
bucksYJL & bucksYJL & deer \\
deer2MB & deer2MB & deer \\
deerA4K & deerA4K & deer \\
deerLO1 & deerFEL, deerLO1, deerOMG, moose1DOG, moose45D, moose6OK9 & deer \\
deerSPL & deerSPL & deer \\
elkML & elkML & deer \\
canieLTT & canieLTT, foxWDFS, huskydog3T, pumaRW & canine \\
doggieMN5 & doggieMN5 & canine \\
foxYSY & foxYSY & canine \\
foxZED & foxZED & canine \\
bunnyQ & bunnyQ, rabbit7L6 & rabbit \\
rabbitFKP & rabbitFKP & rabbit \\
rabbitJM6 & rabbitJM6 & rabbit \\
hogRD & hogRD & cat, raccoon and hog \\
procySTEM & procySTEM & cat, raccoon and hog \\
raccoonVGG & raccoonVGG & cat, raccoon and hog \\
tigerD8H & tigerD8H & cat, raccoon and hog \\
\bottomrule
\end{tabular}
\end{table}


\begin{thebibliography}{99}
\small\setlength{\itemsep}{0pt}
\bibitem{thomas1981} F.~Thomas and O.~Johnston. \emph{The Illusion of Life: Disney Animation}. Abbeville Press, 1981.
\bibitem{ha2018} D.~Ha and J.~Schmidhuber. World models. arXiv preprint, 2018. DOI: \url{https://doi.org/10.48550/arXiv.1803.10122}
\bibitem{hafner2023} D.~Hafner, J.~Pasukonis, J.~Ba, and T.~Lillicrap. Mastering diverse domains through world models. arXiv preprint, 2023. DOI: \url{https://doi.org/10.48550/arXiv.2301.04104}
\bibitem{bruce2024} J.~Bruce et al. Genie: Generative interactive environments. In \emph{Proceedings of the 41st International Conference on Machine Learning}, PMLR 235:4603--4623, 2024.
\bibitem{amarnath_body} Amarnath R. Learning how a body moves: Few-shot body inference for visual world models of animated characters. arXiv preprint, 2026. DOI: \url{https://doi.org/10.48550/arXiv.2611.28842}
\bibitem{amarnath_transfer} Amarnath R. Action transfer across character body plans in latent-action world models: An empirical study of animated characters. arXiv preprint, 2026. DOI: \url{https://doi.org/10.48550/arXiv.2611.10523}
\bibitem{li2021dt4d} Y.~Li, H.~Takehara, T.~Taketomi, B.~Zheng, and M.~Nie{\ss}ner. 4DComplete: Non-rigid motion estimation beyond the observable surface. In \emph{Proceedings of the IEEE/CVF International Conference on Computer Vision (ICCV)}, 2021. DOI: \url{https://doi.org/10.1109/ICCV48922.2021.01247}
\bibitem{oh2015} J.~Oh, X.~Guo, H.~Lee, R.~Lewis, and S.~Singh. Action-conditional video prediction using deep networks in Atari games. In \emph{Advances in Neural Information Processing Systems (NeurIPS)}, 2015. DOI: \url{https://doi.org/10.48550/arXiv.1507.08750}
\bibitem{valevski2024} D.~Valevski, Y.~Leviathan, M.~Arar, and S.~Fruchter. Diffusion models are real-time game engines. In \emph{International Conference on Learning Representations (ICLR)}, 2025. arXiv: \url{https://doi.org/10.48550/arXiv.2408.14837}
\bibitem{alonso2024} E.~Alonso, A.~Jelley, V.~Micheli, A.~Kanervisto, A.~Storkey, T.~Pearce, and F.~Fleuret. Diffusion for world modeling: Visual details matter in Atari. In \emph{Advances in Neural Information Processing Systems (NeurIPS)}, 2024. DOI: \url{https://doi.org/10.48550/arXiv.2405.12399}
\bibitem{assran2023} M.~Assran, Q.~Duval, I.~Misra, P.~Bojanowski, P.~Vincent, M.~Rabbat, Y.~LeCun, and N.~Ballas. Self-supervised learning from images with a joint-embedding predictive architecture. In \emph{Proceedings of the IEEE/CVF Conference on Computer Vision and Pattern Recognition (CVPR)}, pp.~15619--15629, 2023. DOI: \url{https://doi.org/10.1109/CVPR52729.2023.01499}
\bibitem{lejepa2025} R.~Balestriero and Y.~LeCun. LeJEPA: Provable and scalable self-supervised learning without the heuristics. arXiv preprint, 2025. DOI: \url{https://doi.org/10.48550/arXiv.2511.08544}
\bibitem{mathieu2016} M.~Mathieu, C.~Couprie, and Y.~LeCun. Deep multi-scale video prediction beyond mean square error. In \emph{International Conference on Learning Representations (ICLR)}, 2016. DOI: \url{https://doi.org/10.48550/arXiv.1511.05440}
\bibitem{wu2015} J.~Wu, I.~Yildirim, J.~J. Lim, W.~T. Freeman, and J.~B. Tenenbaum. Galileo: Perceiving physical object properties by integrating a physics engine with deep learning. In \emph{Advances in Neural Information Processing Systems (NeurIPS)}, 2015.
\bibitem{battaglia2016} P.~W. Battaglia, R.~Pascanu, M.~Lai, D.~Rezende, and K.~Kavukcuoglu. Interaction networks for learning about objects, relations and physics. In \emph{Advances in Neural Information Processing Systems (NeurIPS)}, 2016. DOI: \url{https://doi.org/10.48550/arXiv.1612.00222}
\bibitem{yi2020} K.~Yi, C.~Gan, Y.~Li, P.~Kohli, J.~Wu, A.~Torralba, and J.~B. Tenenbaum. CLEVRER: Collision events for video representation and reasoning. In \emph{International Conference on Learning Representations (ICLR)}, 2020. DOI: \url{https://doi.org/10.48550/arXiv.1910.01442}
\bibitem{tan2026} K.~Tan, S.~Xu, X.~Xu, S.~Tao, Y.~Li, H.~Hong, Y.~Feng, H.~Du, and Z.~Wang. What can latent world models know? Physical information in multimodal predictive representations. arXiv preprint, 2026. DOI: \url{https://doi.org/10.48550/arXiv.2607.27017}
\bibitem{zha2023} K.~Zha, P.~Cao, J.~Son, Y.~Yang, and D.~Katabi. Rank-N-Contrast: Learning continuous representations for regression. In \emph{Advances in Neural Information Processing Systems (NeurIPS)}, 2023. DOI: \url{https://doi.org/10.48550/arXiv.2210.01189}
\bibitem{oord2018} A.~van~den Oord, Y.~Li, and O.~Vinyals. Representation learning with contrastive predictive coding. arXiv preprint, 2018. DOI: \url{https://doi.org/10.48550/arXiv.1807.03748}
\bibitem{perez2018} E.~Perez, F.~Strub, H.~de~Vries, V.~Dumoulin, and A.~Courville. FiLM: Visual reasoning with a general conditioning layer. In \emph{Proceedings of the AAAI Conference on Artificial Intelligence}, 2018. DOI: \url{https://doi.org/10.1609/aaai.v32i1.11671}
\end{thebibliography}
\end{document}